\documentclass[11pt]{article}
\usepackage[margin=.95in]{geometry}
\usepackage{amsmath,amsthm,amssymb,mathtools,microtype}
\usepackage[hidelinks]{hyperref}
\hypersetup{pdftitle={Testing rates for rotary transformers},pdfauthor={Byeongchan Lee},pdfkeywords={information-based complexity, optimal recovery, transformers, rotary position embedding, Diophantine approximation}}
\newtheorem{theorem}{Theorem}
\newtheorem{lemma}[theorem]{Lemma}
\newtheorem{corollary}[theorem]{Corollary}
\newtheorem{proposition}[theorem]{Proposition}
\newcommand{\R}{\mathbb R}
\newcommand{\Z}{\mathbb Z}
\newcommand{\T}{\mathbb T}
\newcommand{\E}{\mathbb E}
\newcommand{\eps}{\varepsilon}
\newcommand{\ind}{\mathbf 1}
\newcommand{\Lip}{\operatorname{Lip}}
\newcommand{\diam}{\operatorname{diam}}
\newcommand{\silu}{\operatorname{SiLU}}
\newcommand{\cF}{\mathcal F}
\newcommand{\cT}{\mathcal T}
\newcommand{\cP}{\mathcal P}
\newcommand{\dd}{\mathrm d}
\title{Testing rates for rotary transformers}
\author{Byeongchan Lee}
\date{}
\begin{document}
\maketitle
\begin{abstract}
We study the worst-case discrepancy left undetected when two causal transformers with rotary position embeddings are compared on every word of length at most $N$. For fixed depth $D$ and bounded parameters, the testing deficit is $O((1+\log L_N)^{D-1}/L_N)$, where $L_N$ is an explicit Diophantine statistic of the frequencies. For periodic rotations, including no rotation, the exact order is $(1+\log N)^{D-1}/N$. For suitable capped architectures with one layer and one irrational frequency of irrationality exponent $\mu$, the polynomial testing exponent is $\min\{1,2/(\mu-1)\}$. Some fixed architectures with irrational rotations have no polynomial testing rate. The bounds also give a polynomial separation between standard rotary frequencies and periodic rotations for suitable capped architectures. A complementary minimax theorem determines testing and uniform recovery rates for network classes with a prescribed concave modulus. Its lower bound is realized by decoders with identical short-word outputs.
\end{abstract}

\section{Introduction}
How much information about a transformer on arbitrarily long inputs is contained in its outputs on short words? We study this question for causal decoders with rotary position embeddings. Two decoders $f,g$ from a given class are compared on every word of length at most $N$, and $M_N(f,g)$ is the largest difference found. The largest difference over all finite words is $M_\infty(f,g)$. The testing deficit $\Gamma_N$ is the supremum of $M_\infty-M_N$ over the class. Bounding this deficit turns an exhaustive test on short words into a uniform certificate valid at every length.

The proof replaces a long word by a short representative while controlling the prefix averages used by causal attention. We encode a word by its last letter and the empirical law of relative time, rotary phase and letter. How well a shorter word can reproduce this law depends on the distribution of its rotary phases. Diophantine approximation therefore enters the testing rate even when depth, width and all parameter magnitudes are fixed.

We first study fixed architectures with bounded parameters. Theorem~\ref{fixed} gives a frequency-dependent bound at every depth and the exact order for periodic rotations. Theorem~\ref{exponent} relates the polynomial rate to Diophantine exponents, determines it for one irrational frequency at depth one, and yields the bounds for standard frequencies in Corollary~\ref{standard}. The complementary class of decoders with a prescribed modulus of continuity is treated in Section~\ref{recoveryresults}. With capacity unrestricted, Theorem~\ref{rate} gives matching testing and recovery bounds. Its lower bound is attained by actual decoders that agree exactly on the entire test set.

The information consists of all exact labels on the prescribed short-word set, and the complexity parameter is the maximum tested length $N$.

\section{Model and main results}
Let $\Sigma$ be a nonempty finite alphabet, $X=\Sigma^+$ and $X_N=\{x:1\le |x|\le N\}$. A distinct start is at index zero. Frequencies $\alpha\in\T^p$ are measured in turns, where $\T=\R/\Z$. Write $G=\overline{\Z\alpha}$ and $r=\dim G$.

Write $M_N(f,g)=\max_{X_N}|f-g|$ and $M_\infty(f,g)=\sup_X|f-g|$. For a family $\cF$ put $\Gamma_N(\cF)=\sup_{f,g\in\cF}(M_\infty-M_N)$. The prescribed information contains $Q_N=\sum_{j=1}^N|\Sigma|^j$ labels per decoder. We report rates in $N$; for $|\Sigma|\ge2$, a rate $N^{-a}$ corresponds to $(\log Q_N)^{-a}$.

\paragraph{Architecture.}
We use a pre-normalized decoder of Llama type \cite{llama}, with root mean square normalization \cite{rmsnorm}, rotary attention \cite{rope} and a gated feed-forward map \cite{glu}, in real arithmetic and with no other positional terms or length scaling. Write $R(h)=h/\sqrt{\|h\|^2/w+\eta}$ for width $w$ and fixed $\eta>0$. The states $h_0,\ldots,h_n\in\R^w$ start as token embeddings, with the start token at index zero. Each of the $D$ layers forms $r_i=\chi_A\odot R(h_i)$ with a gain vector $\chi_A\in\R^w$, then
\[
 L^a_{ij}=d_h^{-1/2}\langle U_iQ_a r_i,U_jK_a r_j\rangle,\quad
 A_i^a=\frac{\sum_{j=0}^i e^{L^a_{ij}} V_a r_j}{\sum_{j=0}^i e^{L^a_{ij}}},\qquad
 u_i=h_i+O\,\mathrm{concat}_a A_i^a .
\]
Here $a$ runs over the heads, $Q_a,K_a,V_a,O$ are weight matrices, the head dimension $d_h$ is even, and $U_i$ rotates the coordinate planes of $\R^{d_h}$ by the angles $2\pi i\alpha_j$. With a second gain vector $\chi_M$ and $v_i=\chi_M\odot R(u_i)$, the updated state and final scalar readout are
\[
 h'_i=u_i+W_{\mathrm{out}}[\silu(W_{\mathrm{in}} v_i)\odot W_{\mathrm{gate}} v_i],\qquad
 f(x)=w_o^\top R(h_n^D),\quad \silu(t)=t/(1+e^{-t}).
\]
Here $W_{\mathrm{in}},W_{\mathrm{gate}},W_{\mathrm{out}}$ are weight matrices. Let $\cT_\alpha$ allow arbitrary finite depth and width, finite unrestricted weights, and padding planes with zero frequency. One head can use all $p$ planes. The value projections receive no direct positional input. The upper bounds allow arbitrary finite multihead architectures with these frequencies.

A frequency statistic, with the empty minimum omitted, is
\begin{equation}\label{frequency}
 L_N=\min\left(N,\ \min_{\substack{k\in\Z^p\\ k\cdot\alpha\notin\Z}}
     \{\|k\|_1+N\|k\cdot\alpha\|_{\T}\}\right).
\end{equation}
Only $\|k\|_1<N$ need be checked for improvement over $N$. Here and below $L_N\to\infty$ since each fixed nontrivial frequency has positive distance to zero.

\subsection{Testing at fixed depth}\label{fixedresults}
Let $\cF_D$ be the class of decoders with a fixed architecture, $D\ge1$ blocks and fixed finite parameter caps, including embeddings and gains.

\begin{theorem}[Frequency-dependent testing at fixed depth]\label{fixed}
For every $\alpha$, every word $x$ longer than $N$ has a representative $y$ of length $N$ with the same last letter and
\[
 \sup_{f\in\cF_D}|f(x)-f(y)|\le C\,\frac{(1+\log L_N)^{D-1}}{L_N} ,
\]
so $\Gamma_N(\cF_D)\le 2C(1+\log L_N)^{D-1}/L_N$. Conversely, for every $\alpha$, if the width is at least four and the caps are sufficiently large, there is one decoder $f\in\cF_D$ with $M_\infty(f,0)-M_N(f,0)\ge c(1+\log N)^{D-1}/N$ for all $N\ge1$. If $q\alpha=0$ for some integer $q\ge1$, then $N/q\le L_N\le N$, so for such classes
\[
 \boxed{\quad \Gamma_N(\cF_D)\asymp\frac{(1+\log N)^{D-1}}N .\quad}
\]
The constants depend on $D$, $\alpha$, $|\Sigma|$, the architecture, the caps and $\eta$.
\end{theorem}
The case without rotation is $q=1$. The representative works simultaneously for all decoders, and the proof controls every causal prefix. The witness establishes a lower bound for the testing deficit; exact short-label agreement will be addressed separately in Theorem~\ref{rate}. For nonperiodic rotations, Theorem~\ref{exponent} sharpens the polynomial rate and determines it for one irrational frequency at depth one.

The periodic order cannot hold for all nonperiodic rotations, even at fixed capacity. The following obstruction uses a phase interval missed by every short word.
\begin{proposition}[Slow testing at fixed capacity]\label{slowfixed}
Suppose $|\Sigma|\ge2$ and $\alpha\in\T$ is irrational. Define the phase covering radius
\[
 r_N^{\mathrm{ph}}(\alpha)=\max_{\theta\in\T}\min_{0\le j\le N}\|\theta+j\alpha\|_\T .
\]
There is a fixed one-block, two-head architecture of width eight, with one $\alpha$-plane and one zero-frequency plane per head, and fixed finite parameter caps, such that
\[
 \Gamma_N(\cF_1)\ge c\bigl(r_N^{\mathrm{ph}}(\alpha)\bigr)^3\qquad(N\ge1).
\]
The caps and $c>0$ can be chosen independently of $\alpha$ and $N$. In particular, for the single frequency $\alpha=\sum_{j\ge1}10^{-j!}$, this fixed class satisfies $\Gamma_N(\cF_1)\ne O(N^{-\eps})$ for every $\eps>0$.
\end{proposition}
The decoder witnessing the bound may vary with $N$, within the same bounded architecture. Parameter caps constrain the magnitudes of real-valued parameters. Extra inactive blocks give the same obstruction at any fixed depth. We next quantify the dependence on the frequency vector.

\subsection{Arithmetic of the testing exponent}\label{arithresults}
For a fixed architecture with fixed caps let
\[
 \gamma_D(\alpha)=\sup\{s\ge0:\ \Gamma_N(\cF_D)=O(N^{-s})\}.
\]
This records the polynomial exponent. It is governed by how closely integer combinations of the frequencies approach integers. Put $|k|=\|k\|_\infty$ and
\[
 \tau(\alpha)=\inf\bigl\{\tau\ge0:\ \text{for some }c>0,\ \|k\cdot\alpha\|_\T\ge c|k|^{-\tau}\text{ whenever }k\in\Z^p,\ k\cdot\alpha\notin\Z\bigr\},
\]
with $\inf\varnothing=\infty$. If $r=\dim G\ge1$ then $\tau(\alpha)\ge r$. For one irrational frequency $\tau(\alpha)=\mu(\alpha)-1$, where $\mu(\alpha)\in[2,\infty]$ is the irrationality exponent.

\begin{theorem}[Arithmetic of the testing exponent]\label{exponent}
Suppose $r=\dim G\ge1$.
\begin{enumerate}
\item[(a)] For every architecture, every depth and all finite caps, $\gamma_D(\alpha)\ge 2/(2+\tau(\alpha))$.
\item[(b)] Let $|\Sigma|\ge2$, let the width be at least four, let the first block have at least two heads containing all planes $\alpha$, and let the caps be sufficiently large, depending on $\alpha$. If $\tau(\alpha)<\infty$, then
\[
 \gamma_D(\alpha)\le\min\Bigl\{1,\frac{r+5}{3\,\tau(\alpha)}\Bigr\}\le\min\Bigl\{1,\frac{r+5}{3r}\Bigr\}.
\]
More generally $\gamma_D(\alpha)\le(|J|+5)/(3\tau(\alpha_J))$ for every nonempty set $J$ of coordinates such that $1$ and $\alpha_j$, $j\in J$, are rationally independent and $\tau(\alpha_J)<\infty$. If these heads also contain a plane with zero frequency and $\tau(\alpha)=\infty$, then $\gamma_D(\alpha)=0$.
\item[(c)] Let $p=1$ and $\mu=\mu(\alpha)<\infty$. For architectures as in (b),
\[
 \gamma_1(\alpha)=\min\Bigl\{1,\frac2{\mu-1}\Bigr\},\qquad
 \frac2\mu\le\gamma_D(\alpha)\le\min\Bigl\{1,\frac2{\mu-1}\Bigr\}\quad(D\ge2).
\]
In particular $\gamma_D(\alpha)=1$ at every depth if $\mu=2$. If $\mu<3$, then $\Gamma_N(\cF_1)\asymp1/N$.
\item[(d)] Suppose $|\Sigma|\ge2$, the width is at least four and the first block has at least $2\nu+1$ heads containing the planes indexed by $J$, where $\nu=|J|\ge1$, $1,\alpha_j$ for $j\in J$ are rationally independent, and $\tau(\alpha_J)<\infty$. With sufficiently large fixed caps,
\[
 \gamma_D(\alpha)\le\min\Bigl\{1,\frac{\nu+9}{5\,\tau(\alpha_J)}\Bigr\}.
\]
For $\nu>1$ the coefficient $(\nu+9)/5$ is smaller than $(\nu+5)/3$ in the corresponding coordinate-subset bound in (b).
\end{enumerate}
\end{theorem}
For periodic rotations Theorem~\ref{fixed} gives exponent one. Under the architecture and cap assumptions in (b), every frequency vector with $\dim G\ge3$ and $\tau(\alpha)<\infty$ has exponent strictly smaller than one. These classes are therefore polynomially slower to test than no rotation. If $\tau(\alpha)=\infty$, the zero-frequency-plane clause in (b) instead gives exponent zero. Upper bounds on $\gamma_D$ concern the behavior along infinitely many $N$. By (a) the rate is polynomial whenever $\tau(\alpha)<\infty$. Almost every $\alpha\in\T^r$ has $\tau(\alpha)=r$ by the Borel--Cantelli lemma, and then $2/(r+2)\le\gamma_D(\alpha)\le\min\{1,(r+5)/(3r)\}$ for the classes in (b).

\subsection{Standard rotary frequencies}\label{standardresults}
\begin{corollary}[Standard RoPE frequencies]\label{standard}
Let $\alpha_j=b^{-j/M}/(2\pi)$, $0\le j<M$, with integers $b\ge2$ and $M\ge1$, and let $g=[\mathbb Q(b^{1/M}):\mathbb Q]$. Then $\dim G=g$ and $g\le\tau(\alpha)<\infty$. For architectures as in Theorem~\ref{exponent}(b),
\[
 0<\frac2{2+\tau(\alpha)}\le\gamma_D(\alpha)\le\min\Bigl\{1,\frac{g+5}{3\,\tau(\alpha)}\Bigr\}\le\min\Bigl\{1,\frac{g+5}{3g}\Bigr\}.
\]
For head dimension $2M=128$ the last bound is $7/16$ if $b=10^4$, where $g=16$, and $23/64$ if $b=5\cdot10^5$, where $g=64$.
If the first block has at least $2\nu+1$ heads, each containing these rotary planes, for some $1\le\nu\le g$, Theorem~\ref{exponent}(d) additionally gives
\[
 \gamma_D(\alpha)\le\min\Bigl\{1,\frac{\nu+9}{5\nu}\Bigr\},
\]
provided the fixed caps are sufficiently large for that construction. Thus at least $31$ heads give $\gamma_D\le8/25$ for either example. For $b=10^4$, at least $33$ heads give $\gamma_D\le5/16$ by taking $\nu=g=16$.
\end{corollary}
Under the stated architecture and cap assumptions, fully rotated standard heads therefore have a polynomial testing rate that is strictly slower than the periodic rate when $g\ge3$. For the single plane $\alpha=1/(2\pi)$, Theorem~\ref{exponent}(c) gives $\gamma_1=\min\{1,2/(\mu(\pi)-1)\}$, since a nonzero rational scaling and inversion preserve the irrationality exponent. The published bound $\mu(\pi)\le7.1033$ in \cite{zz} yields $\gamma_1\ge0.327$.

\subsection{Optimal recovery with a prescribed modulus}\label{recoveryresults}
We now allow unrestricted finite capacity and impose a common modulus of continuity. The relevant metric records the last letter and the empirical law of relative time, phase and letter.
Let $\lambda$ be Haar probability on $G$. Set $B=[0,1]\times G$, $b=\dd t\otimes\lambda$. Use sum distances with geodesic circle distance and discrete letter distance. Write
\[
 \nu_x=\frac1n\sum_{i=1}^n\delta_{(i/n,(i-n)\alpha,x_i)},\quad
 b_n=(\mathrm{pr}_{B})_\#\nu_x,\qquad
 d(x,y)=\ind_{x_n\ne y_m}+W_1(\nu_x,\nu_y)
\]
for lengths $n,m$. $W_1$ is minimum expected transportation distance. $K$ is the closure of the embedded $X$ in $\Sigma\times\cP(B\times\Sigma)$. This is an injection since the time marginal determines length and all letters can be read from the atoms. Put
\[
 K_\partial=\{(a,\nu): a\in\Sigma,\ (\mathrm{pr}_B)_\#\nu=b\}.
\]

The space $K$ is compact, $K=X\sqcup K_\partial$, and every finite word is isolated. Section~\ref{geometry} proves this description. A function on $X$ extends continuously to $K$ if and only if it is uniformly continuous for $d$; we identify functions in $C(K)$ with their restrictions to $X$.

Let $\Omega$ be a nonzero continuous nondecreasing concave modulus on $[0,\infty)$ with $\Omega(0)=0$, and define
\[
 \cF_\Omega=\{f\in\cT_\alpha:\ |f|\le1,\quad
 |f(x)-f(y)|\le\Omega(d(x,y))\ \text{on }X\}.
\]
\begin{theorem}[Sharp testing and recovery]\label{rate}
For uniformly bounded $\cF\subset C(K)$, $\Gamma_N(\cF)\to0$ if and only if $\cF$ is equicontinuous on $K$, equivalently relatively compact for the uniform norm. Moreover, for the network class above,
\[
 \boxed{\quad \Gamma_N(\cF_\Omega)\asymp
 \inf_A\sup_{f\in\cF_\Omega}\|A(f|_{X_N})-f\|_{\infty,X}
 \asymp\min\{1,\Omega(1/L_N)\}.\quad}
\]
$A$ ranges over unrestricted prediction rules with all exact short labels. Constants depend only on $\alpha,p,|\Sigma|$. The lower bound uses two decoders coinciding identically on $X_N$. The same rates hold for the analogous ball of $C(K)$.
\end{theorem}
In particular, without rotation a Lipschitz ball has rate $1/N$. For one irrational rotation with bounded continued-fraction coefficients the rate is $N^{-1/2}$. Certain other irrational rotations have no polynomial rate. The lower bound is realized for each $N$ by length-only decoders in $\cF_\Omega$, with depth and weights allowed to depend on $N$. The frequencies enter through the prescribed modulus.

\section{Relation to prior work}\label{related}
\paragraph{Length generalization.}
Huang et al.~\cite{huang} characterize identification in the limit for an idealized norm-regularized learner. Izzo et al.~\cite{izzo} give quantitative bounds on a length $N$ such that closeness of two limit transformers on words through length $N$ implies closeness on all words. They replace a long string by a short one that preserves the statistics relevant to the network. Their bounds are explicit in the parameters of one-layer and certain two-layer models. We study bounded-score rotary decoders at arbitrary fixed depth, and determine sharp orders or polynomial exponents in several cases. The two analyses use different architectural assumptions. The prescribed-modulus result, Theorem~\ref{rate}, additionally gives a matching recovery lower bound with exact short-label agreement. For exact recognition by C-RASP programs, Chen et al.~\cite{chen} obtain computable length bounds for restricted classes, while Yang et al.~\cite{yang} show that no computable bound exists already at two layers and that the length complexity of fixed-precision transformers is exponential. Those results concern exact decisions, whereas we approximate real outputs uniformly. Joint bounds in sample size and length at fixed precision are given in \cite{henry}. Empirically, the choice of positional encoding strongly affects length generalization \cite{kazemnejad}, and causal models without positional encoding still acquire positional information \cite{haviv}.

\paragraph{Limits and regularity.}
Representing inputs by probability measures gives statements about transformers that do not depend on the number of tokens \cite{fhp25}. Furuya et al.~\cite{curve} compactify sampling grids jointly and characterize uniform approximation across resolutions for token paths with a common modulus of continuity. Here the inputs are arbitrary finite words, and the boundary records the time--phase--letter measure together with the final letter. The $O(1/n)$ influence of a single nonfinal letter goes back to Hahn \cite{hahn}. The compactness criterion in Theorem~\ref{rate} is related to the characterization of testable graph parameters by convergence \cite{borgs}. For $\alpha=0$ and two letters, the measure component of $K_\partial$ is the binary-word limit space of \cite{word}.

\paragraph{Equidistribution.}
Transport rates for Kronecker sequences were obtained by Fourier methods in \cite{steinerberger,brown,borda}. For badly approximable $\alpha\in\R^p$ with $p\ge2$ the sequence $(j\alpha)_{j\le N}$ has the optimal order $N^{-1/p}$. Lemma~\ref{grid} treats the joint law of time and phase. It is two-sided for every fixed $\alpha$, including rationally dependent frequencies, and gives $N^{-1/(p+1)}$ in the badly approximable case because time acts as an additional coordinate. The rounding steps in Lemmas~\ref{round} and~\ref{prefix} are instances of the chairman assignment problem \cite{tijdeman}; we include a flow proof. The exponent bounds combine the Fourier decay caused by optimizing over letters with the small denominators $\|k\cdot\alpha\|_\T$ in orbit averages.

\section{The geometry of ordinary test sets}\label{geometry}
We establish the common geometric estimates used in the testing and recovery proofs: discrepancy of the unmarked grids, rounding of letters, and the covering radius of the short-word set.

\begin{lemma}\label{grid}
$c/L_n\le W_1(b_n,b)\le C/L_n$.
\end{lemma}
\begin{proof}
For the lower bound the mean time differs by $1/(2n)$. For a nontrivial $k$ in \eqref{frequency} take $\beta\in[-1/2,1/2]$ representing $k\cdot\alpha$. The function
\[
 \cos 2\pi(k\cdot\theta-n\beta(t-1))
\]
equals one on the grid and has integral zero under $b$. Its Lipschitz constant is at most $2\pi(\|k\|_1+n|\beta|)$. This proves the desired bound by coupling.

For the upper bound we give a smoothing argument valid also for dependent phases. Work on $\R\times G$, initially with the locally finite measure
\[
 \xi=\frac1n\sum_{j\in\Z}\delta_{(j/n,(j-n)\alpha)}.
\]
For $R=c_p L_n$ sufficiently large choose a nonnegative Schwartz probability density $J_R(t)=R J(Rt)$ on $\R$ with Fourier support $[-R,R]$, obtained by squaring the modulus of a band-limited Schwartz function and normalizing. Also choose a nonnegative probability density $H_R$ on $G$, a sum of characters with ambient representatives $\|k\|_1\le C_p R$, whose mean distance from zero is $O_G(1/R)$.

Here is one construction of $H_R$. Put $M=\lfloor R\rfloor$ and restrict to $G$ the product over coordinates of
\[
 \left|\frac1M\sum_{j=0}^{M-1}e^{2\pi i j\theta_a}\right|^{2s},
 \qquad 2s>p+2,
\]
then normalize. A closed subgroup of a torus is a finite union of translates of a subtorus (equivalently use Smith normal form on its annihilator). In particular for $r=\dim G$ small balls at zero have mass comparable to radius to the power $r$, including $r=0$. The product is bounded below on a ball of radius $c_p/M$ and above by $C_p(1+M\,\mathrm{dist}(\theta,0))^{-2s}$ by the geometric sum. Summing dyadic annuli gives the stated first moment. The trivial group uses $H_R=1$.

The convolution $\xi*(J_R\otimes H_R)$ is exactly $\dd t\otimes\lambda$ on the infinite cylinder. Indeed for a character of $H_R$ with representative $k$, the time coefficient up to a phase is
\[
 \frac1n\sum_{j\in\Z}J_R(t-j/n)e^{-2\pi i j k\cdot\alpha}.
\]
By Poisson summation its frequencies are $n(l-k\cdot\alpha)$, $l\in\Z$, with coefficients the Fourier transform of $J_R$ there. For a nontrivial character none is in the support, since $(C_p+1)R<L_n$. For the trivial character only frequency zero remains, with coefficient one after combining identical characters. Choose $c_p$ small enough for these inequalities.

Smoothing $b_n$ moves its mass by $O(1/R)$ in mean. On the strip $0<t\le1$ its smoothed density is dominated by the constant density one from the infinite cylinder. The mass leaking outside is at most $\E|Z|+2/n$ for $Z$ of density $J_R$, by counting grid points that exit for a fixed shift. Clamp the time to $[0,1]$, then transport the escaped mass to the missing mass at bounded cost per unit. This proves the upper bound. Bounded $L_n$ is covered by increasing the constant.
\end{proof}

\begin{lemma}[Rounding marks]\label{round}
For any probability $\nu$ on $B\times\Sigma$ with marginal $b'$ and prescribed last letter $a$, some word $y$ of length $N$ ending in $a$ satisfies
\[
 W_1(\nu,\nu_y)\le W_1(b',b_N)+ C N^{-1/(1+r)},\quad r=\dim G .
\]
\end{lemma}
\begin{proof}
Carry the conditional letter probabilities along an optimal coupling of the base marginals. Each grid point now has one unit of fractional letters in units of $1/N$. Order the $N$ sites along a path of length $O(N^{1-1/(1+r)})$. Indeed $B$ can be covered by finitely many Lipschitz images of unit cubes of dimension $1+r$. In each cube use a grid with $\lceil N^{1/(1+r)}\rceil$ subdivisions per side, traverse cells in a snake order and detour to assigned points. The inter-cube jumps cost a bounded amount.

Along the path round to one letter per site with cumulative errors less than one per letter. For completeness, send one unit of flow from each site into one of its letter nodes at the corresponding path index. Each letter has its own forward chain to a common sink, with the edge leaving index $i$ constrained between floor and ceiling of that letter's desired cumulative count through $i$. Fractional assignments give a feasible flow. Integer capacities and supplies imply an integral feasible flow by network flow integrality. For a 1-Lipschitz test function, summation by parts for each letter bounds the unnormalized integration error by path length plus a bounded endpoint term, subtracting a common constant first. Divide by $N$ and use transport duality. Forcing the final letter costs at most $1/N$.
\end{proof}
\paragraph{The limit space.}
The space $K$ is compact, because it is closed in the compact space $\Sigma\times\cP(B\times\Sigma)$, and $d$ extends to a metric on $K$ that induces its topology. Moreover $K=X\sqcup K_\partial$, and each finite word is isolated in $K$. To see this, let $x$ run through a sequence of words that converges in $K$. If the lengths are bounded, the sequence is eventually constant. If they are unbounded, then $b_n\to b$ along a subsequence with $n\to\infty$ by Lemma~\ref{grid}, because $L_n\to\infty$. So the limit lies in $K_\partial$, and it is not a finite word, whose time marginal has atoms. Conversely, Lemmas~\ref{grid} and~\ref{round} with $b'=b$ show that every element of $K_\partial$ is a limit of words.

\paragraph{The covering radius.}
Set $\rho_N=\sup_{x\in K} d(x,X_N)$. We prove
\begin{equation}\label{radius}
 \min_{m\le N}W_1(b_m,b)\ \asymp\ \rho_N\ \asymp\ 1/L_N .
\end{equation}
All constants here may depend on the fixed group and alphabet. The first quantity is a lower bound by projection of any boundary point.

Any $N$ sites leave at least half of $b$ at distance $\ge c N^{-1/(1+r)}$ by the ball volume upper bound. Thus the rounding error is at most $C W_1(b_N,b)$. For lengths $n>N$ use the triangle inequality through $b$ and Lemma~\ref{grid}, noting that $L_n$ is nondecreasing. For the boundary take $b'=b$. This proves \eqref{radius}.

\section{Testing at fixed depth}\label{fixedproof}
We prove Theorem~\ref{fixed} without a periodicity assumption. Constants may depend on $\alpha$, $|\Sigma|$, the architecture, the caps and $\eta$, but not on $N$ or on the words. Write $r=\dim G$. Choose $R=c_\alpha L_N$ with a sufficiently small fixed $c_\alpha>0$, and put $\delta=1/R$. We may assume $R\ge2$; bounded $L_N$ is covered by boundedness of the outputs. We choose $c_\alpha\le1$, so $1/N\le\delta$. The ball-volume bound following Lemma~\ref{round}, together with Lemma~\ref{grid}, gives $L_N^{r+1}\le C N$. Consequently
\begin{equation}\label{cellbudget}
 R^r/N\le C\delta .
\end{equation}

\begin{lemma}[Simultaneous prefix approximation]\label{prefix}
Every word $x$ of length $n>N$ has a word $y$ of length $N$ with the same last letter and the following property. Let $g(s,\theta,a)$ be a bounded vector-valued, right-continuous step function of $s$, with finitely many jumps and uniformly Lipschitz dependence on $\theta$. Put
\[
 M=\|g\|_\infty,\quad A=\sup_{s,a}\Lip_\theta g(s,\cdot,a),\quad
 V_{\delta,t}(g)=\sum_{\delta<s\le t}\sup_{\theta,a}\|g(s,\theta,a)-g(s-,\theta,a)\| .
\]
The sum is over its jump times. For every $\delta\le t\le1$,
\begin{equation}\label{prefixestimate}
 \left\|\int_{(0,t]\times G\times\Sigma}g\,\dd(\nu_x-\nu_y)\right\|
 \le C\delta\bigl(M+tA+V_{\delta,t}(g)\bigr).
\end{equation}
The same $y$ works for every such $g$ and every $t$.
\end{lemma}
\begin{proof}
Use the nonnegative product kernel $\kappa_R=J_R\otimes H_R$ from Lemma~\ref{grid}. Since $L_m\ge L_N$ for $m\ge N$, the same proof on the infinite cylinder gives
\begin{equation}\label{cylindersmooth}
 \xi_m*\kappa_R=\dd s\otimes\lambda,\qquad
 \xi_m=\frac1m\sum_{j\in\Z}\delta_{(j/m,(j-m)\alpha)},\qquad m\ge N.
\end{equation}
Both the mean absolute time displacement and the mean phase displacement of the kernel are at most $C\delta$.

Extend the letters of $x$ arbitrarily to indices in $\Z$, using ordinary letters also at index zero. This extension is only for the present measure construction; the decoder's start will be treated separately. Smooth the resulting marked measure with $\kappa_R$, keeping its letters unchanged. By \eqref{cylindersmooth} the result has the form
\[
 q_a(s,\theta)\,\dd s\,\dd\lambda(\theta),\qquad q_a\ge0,\quad \sum_a q_a=1 .
\]
Give every site $j\in\Z$ of the $N$-grid the fractional letters
\[
 p_{j,a}=\int_{\R\times G}J_R(s-j/N)H_R(\theta-(j-N)\alpha)
 q_a(s,\theta)\,\dd s\,\dd\lambda(\theta).
\]
They are nonnegative and sum to one. The kernel couples this fractional marked grid to the same density $q$: its marginal at $(s,\theta,a)$ is $q_a(s,\theta)$ by \eqref{cylindersmooth}. Thus we have two couplings preserving letters, from the marked $n$-grid to $q$, and from the fractional $N$-grid to $q$.

Here is a uniform bound on crossings of any time threshold $u$ in either coupling. For a fixed time shift $z$, at most $m|z|+1$ points of the $1/m$ grid cross $u$. After averaging over the time kernel, their mass is at most
\begin{equation}\label{crossing}
 \E|Z|+1/m\le C\delta,\qquad m\in\{n,N\}.
\end{equation}
This remains true after summing the marked couplings over letters, since their unmarked marginals are the kernel couplings in \eqref{cylindersmooth}. The phase transportation cost for grid sites in $(0,t]$ is at most $C\delta(t+1/m)$.

Replace $g(s,\theta,a)$ by $g(\max\{s,\delta\},\theta,a)$ on $(0,t]$, and extend it constantly in time outside $[\delta,t]$ before multiplying by $\ind_{(0,t]}$. The replacement changes each grid integral by at most $CM\delta$. In either coupling the two endpoint masks cost at most $CM\delta$ by \eqref{crossing}; the phase changes cost at most $CA\delta(t+1/m)$; and the time jumps cost at most $C\delta V_{\delta,t}(g)$ by applying \eqref{crossing} at each jump. Since $1/m\le\delta\le t$, comparison through $q$ proves \eqref{prefixestimate} with the fractional $N$-grid in place of $\nu_y$.

It remains to round these fractions without losing the estimate. Partition $G$ into $J\le C\delta^{-r}$ cells of diameter at most $C\delta$, choosing a representative phase in each cell. In each cell order the sites $1\le j\le N$ by time and apply the flow rounding from Lemma~\ref{round}. Every letter's cumulative fractional count changes by at most one at every prefix of this order. Replacing phases by cell representatives costs at most $CA\delta(t+1/N)$ in the two grid integrals. After the same truncation below $\delta$, summation by parts in each cell bounds the remaining error by
\[
 \frac{C J}{N}\bigl(M+V_{\delta,t}(g)\bigr)+CM\delta
 \le C\delta\bigl(M+V_{\delta,t}(g)\bigr)
\]
using \eqref{cellbudget}. Finally, forcing the last letter to agree with $x$ costs at most $2M/N$. The construction is independent of $g$ and $t$.
\end{proof}

\paragraph{States at common times and phases.}
Let $z\in\{x,y\}$ have length $m$, and write $\theta_i=(i-m)\alpha$. For $c=(a,\theta)\in\Sigma\times G$ and $0\le t\le1$ define the state $h^z_\ell(c,t)$ of a hypothetical query. Initially it is the embedding of $a$. In layer $\ell$ it has previous state $h^z_{\ell-1}(c,t)$, attends to the start and to all positions $1\le i\le mt$ with states $h^z_{\ell-1}((z_i,\theta_i),i/m)$, and uses query phase $\theta$. The start has phase $-m\alpha$ and its actual, word-independent state. Apply the residual and pointwise maps as usual. The relative rotation identity shows inductively that $h^z_\ell((z_i,\theta_i),i/m)$ is the actual state at position $i$.

These states are uniformly bounded and uniformly Lipschitz in the query phase $\theta$. For the latter claim, the keys are fixed when the hypothetical query phase changes; bounded scores and the quotient inequality give a Lipschitz constant independent of the number of keys. Induct over the layers. For a fixed $c$, the state is right-continuous and constant between grid points, with jump at $i/m$ at most $C/i$, uniformly in $c$. Indeed adding one key to a bounded normalized average costs $O(1/i)$, and the previous query-state jump contributes a constant times its size. The initial state has no jumps. Therefore, with $u(t)=1+\log(t/\delta)$,
\[
 \sum_{\delta<i/N\le t}\sup_c
 \|h^y_\ell(c,i/N)-h^y_\ell(c,i/N-)\|
 \le C u(t),\qquad t\ge\delta .
\]

\paragraph{Recursion.}
Choose $y$ by Lemma~\ref{prefix} and set $e_\ell(t)=\sup_c\|h^x_\ell(c,t)-h^y_\ell(c,t)\|$. Then $e_0=0$, and for $t\ge\delta$, $\ell\ge1$,
\begin{equation}\label{recur}
 e_\ell(t)\le C\Bigl(e_{\ell-1}(t)+\frac1{nt}\sum_{1\le i\le nt}e_{\ell-1}(i/n)
 +\frac{\delta V_{\ell-1}(t)}t\Bigr),\qquad V_0=1,\quad V_j=u(t)\ (j\ge1).
\end{equation}
To verify this, divide each attention numerator and denominator by the word length. The denominator is at least $c_0(1+\lfloor mt\rfloor)/m\ge c_0t$, since the start is included. First replace the query and ordinary key states of $x$ by those of $y$ at the same letters, phases and times. The quotient inequality gives the first two terms. The start terms have masses $1/n$ and $1/N$; irrespective of their phases, their contribution is at most $C/(Nt)\le C\delta/t$.

What remains is the difference between the integrals of the same numerator or denominator function $g(s,\phi,a)$ over the two marked prefixes. The query is now fixed, and $g$ is a bounded Lipschitz function of the key phase $\phi$ and $h^y_{\ell-1}((a,\phi),s)$. Thus $M,A\le C$. At layer one $g$ is constant in time, so $V_{\delta,t}(g)=0$; in later layers the jump bound gives $V_{\delta,t}(g)\le Cu(t)$. Apply Lemma~\ref{prefix}, divide by the denominator bound, and then use Lipschitz continuity of the pointwise updates. This proves \eqref{recur}.

\paragraph{Upper bound.}
Inductively,
\[
 e_\ell(t)\le C_\ell\frac{\delta}{t}u(t)^{\ell-1},\qquad t\ge\delta,\quad\ell\ge1.
\]
The first layer follows directly from \eqref{recur}. For $\ell\ge2$ the indices $i<n\delta$ in the average contribute $O(\delta/t)$ by boundedness. For the remaining indices, induction gives at most
\[
 \frac{C\delta u(t)^{\ell-2}}t\sum_{n\delta\le i\le nt}\frac1i
 \le\frac{C'\delta u(t)^{\ell-1}}t .
\]
The other terms in \eqref{recur} have the same bound. At $t=1$ both final queries have phase zero and the same letter; the readout is Lipschitz. Since $\delta=1/(c_\alpha L_N)$, this gives the asserted bound on the representative error. The same representative works for every network, so comparison of $f-g$ at $x$ and $y$ gives the bound on $\Gamma_N$. If $q\alpha=0$, every nontrivial frequency in \eqref{frequency} is at distance at least $1/q$ from an integer, whence $N/q\le L_N\le N$. This proves the periodic upper bound as well.

\paragraph{One fixed witness for all lengths.}
Let $\alpha$ be arbitrary. Use unit gains, one active head with zero queries and keys, and zero feed-forward updates. All rotations then disappear. Give every ordinary letter the embedding $e_1$ and the start the embedding $e_2$, and use the third coordinate as a scalar $z$ with initial value zero. The first block averages the normalized second coordinate and writes to $z$, scaled so that $z^1_i=1/(i+1)$ for $i\ge0$. Each later block averages the normalized third coordinate, so
\[
 z^{\ell+1}_i=z^\ell_i+\frac1{i+1}\sum_{j=0}^iF(z^\ell_j),\qquad F(z)=\frac z{\sqrt{(1+z^2)/w+\eta}} .
\]
Both embeddings have norm one, so this includes the start. Since $F$ is increasing and prefix averages preserve monotonicity, each $z^\ell$ is positive and nonincreasing in $i$, and it tends to zero. On the bounded range that occurs, $F(z)$ lies between two positive multiples of $z$. By induction and integral comparison,
\[
 z^D_i\asymp\frac{(1+\log(i+1))^{D-1}}{i+1}.
\]
Choose $\beta>0$ with $\beta z^D_0\le1/2$ and read out the normalized first coordinate minus $\beta$ times the normalized third. On a word of length $n$ this decoder has the value
\[
 f(x)=H(z^D_n),\qquad H(z)=\frac{1-\beta z}{\sqrt{(1+z^2)/w+\eta}} .
\]
On $[0,z^D_0]$ the function $H$ is positive, and $-H'$ lies between two positive constants. Thus $f$ increases with the length to its supremum $H(0)$, and
\[
 M_\infty(f,0)-M_N(f,0)=H(0)-H(z^D_N)\asymp\frac{(1+\log N)^{D-1}}N .
\]
All weights are independent of $N$. A common rescaling of the readout enforces any prescribed output cap. This completes the proof of Theorem~\ref{fixed}.

\subsection{A nonperiodic obstruction with bounded parameters}\label{obstructionproof}
We prove Proposition~\ref{slowfixed}. Choose $\theta_0$ attaining $r_N^{\mathrm{ph}}(\alpha)$ and put $h=r_N^{\mathrm{ph}}(\alpha)/4\le1/8$. No phase $-j\alpha$, $0\le j\le N$, lies in the arc of radius $h$ about $\theta_0$. Use two letters $A,B$, assigning all additional letters the embedding of $B$. Give $A$ the embedding $e_1+e_2$, and give $B$ and the start the embedding $e_1-e_2$. All have norm $\sqrt2$, so their initial RMS normalization has a common constant factor. Linear projections can therefore extract a constant and the indicator of $A$ exactly.

Use two heads of dimension four, each with rotary frequencies $(\alpha,0)$, unit gains and zero feed-forward updates. In the first head choose a constant query $(2,0,2,0)$, key zero for $B$ and the start, and key
\[
 (\cos 2\pi\theta_0,-\sin 2\pi\theta_0,-\cos 2\pi h,0)
\]
for $A$. These are the projected normalized embeddings; absorb their common normalization factor into the projection matrices. The head scaling is $4^{-1/2}=1/2$. At the final query, an $A$ key with terminal-relative phase $\theta$ has logit
\[
 \ell(\theta)=\cos 2\pi(\theta-\theta_0)-\cos 2\pi h,
\]
and every other key has logit zero. Values extract the indicator of $A$ into the first head coordinate. The second head has zero queries and keys and the same values, so it gives the uniform proportion of $A$.

For a word of length $n$, let $p$ be the number of $A$'s divided by $n+1$, and put
\[
 E=\frac1{n+1}\sum_{i:x_i=A}\bigl(e^{\ell((i-n)\alpha)}-1\bigr).
\]
The two scalar head outputs are $(p+E)/(1+E)$ and $p$. Their difference, multiplied by $\gamma=1/4$, is written into the initially blank third residual coordinate. Thus the final state is $e_1\pm e_2+z e_3$, where
\begin{equation}\label{gaphead}
 z=\gamma\frac{E(1-p)}{1+E},\qquad |z|\le\gamma .
\end{equation}
Read out with $e_1+e_3$. Writing $a_0=2/8+\eta$, the scalar output is
\[
 H(z)=\frac{1+z}{\sqrt{a_0+z^2/8}},\qquad
 H'(z)=\frac{a_0-z/8}{(a_0+z^2/8)^{3/2}}.
\]
On $[-1/4,1/4]$, $H$ is positive and its derivative is bounded below by a positive constant depending only on $\eta$. Every matrix entry in this construction is bounded independently of $h,\theta_0,N,\alpha$; only $h$ and $\theta_0$ vary with the chosen arc.

If $n\le N$, every $A$ logit is nonpositive, whence $E\le0$, $z\le0$ and $f(x)\le H(0)$. All-$B$ words attain $H(0)$. Since all outputs are positive,
\[
 M_N(f,0)=H(0).
\]
For increasing lengths, label a position $A$ precisely when its terminal-relative phase lies within $h/2$ of $\theta_0$, using $B$ otherwise. Irrational equidistribution gives $p\to h$ and
\[
 E\longrightarrow E_\infty
 =\int_{-h/2}^{h/2}\bigl(e^{\cos 2\pi u-\cos 2\pi h}-1\bigr)\dd u
 \ge h(\cos\pi h-\cos2\pi h)\ge c_0 h^3.
\]
Here $e^v-1\ge v$ and the last estimate is uniform for $0<h\le1/8$. Also $E_\infty$ is uniformly bounded and $1-h\ge7/8$. By \eqref{gaphead} the limiting $z$ is at least $c_1h^3$, so $M_\infty(f,0)-M_N(f,0)\ge c_2h^3$. This proves the phase-radius bound, since the zero decoder is in the capped class. Rescaling the readout by one fixed positive factor imposes any fixed positive output cap if desired.

For the asserted slow example, set
\[
 q_k=10^{k!},\qquad \frac{a_k}{q_k}=\sum_{j=1}^k10^{-j!},\qquad
 N_k=\left\lfloor q_k^k/16\right\rfloor .
\]
For large $k$, $0<\alpha-a_k/q_k\le2q_k^{-(k+1)}$. Therefore, for $0\le j\le N_k$, the phase $-j\alpha$ is within $1/(8q_k)$ of the grid $q_k^{-1}\Z/\Z$. The midpoint $1/(2q_k)$ between two grid sites is at distance at least $3/(8q_k)$ from every such phase. Consequently
\[
 r_{N_k}^{\mathrm{ph}}(\alpha)\ge\frac3{8q_k},\qquad
 \Gamma_{N_k}(\cF_1)\ge c q_k^{-3}.
\]
For every fixed $\eps>0$, $N_k^\eps q_k^{-3}\asymp q_k^{k\eps-3}\to\infty$. Hence no bound $O(N^{-\eps})$ holds for this one frequency and this one fixed capped class. The witnesses vary with $k$; neither their architecture nor their parameter caps grow.

\section{Arithmetic of the testing exponent}\label{exponentproof}
We prove parts (a)--(c) of Theorem~\ref{exponent} and Corollary~\ref{standard}; the proof of part (d) is in Appendix~\ref{moreheadsproof}. Constants may depend on $\alpha$, $|\Sigma|$, $D$, the architecture, the caps, $\eta$ and auxiliary parameters $\eps,m$, but never on $N$ or on the words.

\paragraph{Rational dependence.}
Since $r=\dim G$, there is a set $J$ of $r$ coordinates such that $1$ and the $\alpha_j$, $j\in J$, are rationally independent, and an integer $d\ge1$ with $d\alpha_i\in\Z+\sum_{j\in J}\Z\alpha_j$ for all $i$. Let $k\cdot\alpha\notin\Z$. Then $d\,k\cdot\alpha$ is an integer plus $k'\cdot\alpha_J$ with $k'\in\Z^J$, $|k'|\le C|k|$. If $k'=0$ then $\|k\cdot\alpha\|_\T\ge1/d$; otherwise $\|k\cdot\alpha\|_\T\ge\|k'\cdot\alpha_J\|_\T/d$. Hence $\tau(\alpha)=\tau(\alpha_J)$. Dirichlet's theorem gives, for each $\Lambda\ge1$, some $0\ne k\in\Z^J$ with $|k|\le\Lambda$ and $\|k\cdot\alpha_J\|_\T\le C\Lambda^{-r}$, so $\tau(\alpha)\ge r$.

\subsection{Transfer from prefixes to decoders}
The states $h^z_\ell((a,\theta),t)$ of Section~\ref{fixedproof} are defined by the same formulas for all $\theta\in\T^p$. Write $\|\cdot\|_{C^m}$ for the $C^m(\T^p)$ norm, maximized over letters.

\begin{lemma}\label{smoothstates}
For every $m$ there is $C_m$ such that $\|h^z_\ell((a,\cdot),t)\|_{C^m}\le C_m$, and the jump of $h^z_\ell$ at $t=i/|z|$ has $C^m$ norm at most $C_m/i$.
\end{lemma}
\begin{proof}
Induct over the layers. The output of a head is $A(v)=\sum_je^{\langle v,\kappa_j\rangle}\upsilon_j/\sum_je^{\langle v,\kappa_j\rangle}$, where $v$ is the rotated and scaled query and the keys $\kappa_j$ and values $\upsilon_j$ are bounded. Its derivatives in $v$ are polynomials in moments of bounded vectors under the attention weights. They are bounded independently of the number of keys. One additional key with value $\upsilon$ changes $A$ by $\pi(v)(\upsilon-A(v))$, where $\pi$ is its weight. Bounded scores give $\pi=O(1/i)$, and every derivative of $\pi$ is $\pi$ times a bounded factor. The query $v$ is a smooth function of $\theta$ and of the previous state, and $R$ and the feed-forward maps are smooth. Now use the chain rule.
\end{proof}

\begin{lemma}[Transfer]\label{transfer}
Fix $m$ and let $1/N\le\Delta\le1$. Suppose that every word $x$ of length $n>N$ has a word $y$ of length $N$ with the same last letter such that
\begin{equation}\label{prefixsmooth}
 \left\|\int_{(0,t]\times G\times\Sigma}g\,\dd(\nu_x-\nu_y)\right\|\le\Delta\bigl(M_m(g)+V_m(g)\bigr)
\end{equation}
for all $\Delta\le t\le1$ and all bounded $g(s,\theta,a)$ that are right-continuous step functions of $s$, constant on $[0,\Delta]$, with jumps only at multiples of $1/N$. Here $M_m(g)=\sup_s\|g(s)\|_{C^m}$ and $V_m(g)$ is the sum of the $C^m$ norms of the jumps. Then $\Gamma_N(\cF_D)\le C\Delta(1+\log(1/\Delta))^{D-1}$.
\end{lemma}
\begin{proof}
Repeat the recursion of Section~\ref{fixedproof} with $\delta$ replaced by $\Delta$. After replacing the states of $x$ by those of $y$, the remaining integrands are fixed smooth functions of the key phase and of $h^y_{\ell-1}$. Replace them by their values at $\max\{s,\Delta\}$, at cost $C\Delta$. By Lemma~\ref{smoothstates} they satisfy $M_m\le C$, and $V_m=0$ at the first layer, $V_m\le C B_\Delta$ later, where $B_\Delta=1+\log(1/\Delta)$. The start contributes $O(1/N)$ before division. Thus \eqref{recur} holds with $\Delta$ in place of $\delta$ and $V_j=B_\Delta$ for $j\ge1$. Induction gives $e_\ell(t)\le C_\ell(\Delta/t)B_\Delta^{\ell-1}$ for $t\ge\Delta$: the indices below $n\Delta$ contribute $O(\Delta/t)$ by boundedness, and summing $1/i$ over the remaining indices costs at most $C B_\Delta$. At $t=1$ this is the asserted estimate. The logarithm is global in this argument; no bound by $1+\log(t/\Delta)$ on the full variation is needed.
\end{proof}

\begin{lemma}[Rounding against finitely many functions]\label{fewrounding}
Let $u_1,\ldots,u_H:\{1,\ldots,N\}\to[-1,1]$, and let $p_{i,a}\ge0$ with $\sum_ap_{i,a}=1$. There are letters $y_i$ with
\[
 \Bigl|\sum_{i\le j}u_h(i)(p_{i,a}-\ind_{y_i=a})\Bigr|\le|\Sigma|H\qquad(1\le j\le N,\ 1\le h\le H,\ a\in\Sigma).
\]
For the full sums, $j=N$, one can instead achieve the bound $|\Sigma|h$ for all $h$ simultaneously, whatever $H$ is.
\end{lemma}
\begin{proof}
This is a form of an argument of B\'ar\'any and Grinberg \cite{bg}. Call a site active if its current fractional letters are not all $0$ or $1$. Process the sites in order. Keep all sums over the processed sites at their original values and at most $|\Sigma|H$ processed sites active. If a new site makes the number $S$ of active processed sites exceed $|\Sigma|H$, there are at least $2S$ fractional entries and at most $S+|\Sigma|H<2S$ linear constraints, from the row sums and the preserved sums. Move along a line in the solution space until another entry becomes $0$ or $1$, and repeat. When site $j$ has been processed the sums through $j$ are exact. Only the at most $|\Sigma|H$ active sites among them can change later, by at most one per letter. Round the last active sites arbitrarily.

For the full sums start with all sites. While $S$ sites are active, preserve the sums of those $u_h$ with $|\Sigma|h<S$. There are fewer than $S+S$ constraints, so some entry can be moved to $0$ or $1$. The sums of $u_h$ are exact until at most $|\Sigma|h$ sites are active.
\end{proof}

\subsection{The bound for every frequency vector}
We prove (a). Let $\tau(\alpha)<\tau'<\infty$ and $0<\eps<1$. Put $\Lambda=N^{1/(2+\tau')}$ and $\delta=\Lambda^{-2}\ge1/N$. Take the kernel $H_\Lambda$ on $G$ from the proof of Lemma~\ref{grid}. It is nonnegative and even, it is a sum of characters with representatives $|k|\le C\Lambda$, and the condition $2s>p+2$ gives the second moment $\int\mathrm{dist}(\theta,0)^2H_\Lambda\,\dd\lambda\le C\Lambda^{-2}$. In time use $J_R$ with $R=c\Lambda^2$. A character $k$ that is nontrivial on $G$ satisfies $N\|k\cdot\alpha\|_\T\ge c'N\Lambda^{-\tau'}=c'\Lambda^2$. For small $c$ the Poisson summation argument therefore gives $\xi_m*(J_R\otimes H_\Lambda)=\dd s\otimes\lambda$ for all $m\ge N$. The mean time displacement of the kernel is $O(\delta)$.

We also need cancellation for the reverse marked coupling. After decreasing $c$ if necessary, the same Poisson argument applies to $H_\Lambda(\phi)\sin(2\pi\phi_j)$: its frequencies satisfy $|k|\le C\Lambda+1$ and its Haar integral is zero by evenness. Therefore, for $m\ge N$, $\theta_i=(i-m)\alpha$, every $s\in\R$, $\theta\in G$ and every coordinate $j$,
\begin{equation}\label{reversecancel}
 \frac1m\sum_{i\in\Z}J_R(s-i/m)H_\Lambda(\theta-\theta_i)
 \sin\bigl(2\pi(\theta_j-\theta_{ij})\bigr)=0 .
\end{equation}
For $v\in\T^p$, Taylor's theorem in geodesic representatives gives, uniformly in $\theta$,
\[
 g(s,\theta-v,a)=g(s,\theta,a)
 -\frac1{2\pi}\sum_j\partial_jg(s,\theta,a)\sin(2\pi v_j)
 +O\bigl(M_2(g)\,\mathrm{dist}(v,0)^2\bigr).
\]
The remainder estimate also holds away from zero by boundedness of $g$ and its derivatives.

Given $x$, define the density $q_a$ and the fractional letters on the $N$-grid as in Lemma~\ref{prefix}, using the present kernel. In the forward coupling, evenness cancels the linear phase term for each fixed source letter. In the reverse coupling the letters have probabilities $q_a(s,\theta)$; these need not be even in the displacement. Instead, first move the prefix mask and the time argument to the continuous endpoint $(s,\theta)$. This costs at most $C\delta(M_0+V_0)$ by \eqref{crossing}. The linear phase term then vanishes by \eqref{reversecancel}, even after multiplication by $q_a(s,\theta)\partial_jg(s,\theta,a)$. Summing over letters bounds the remaining quadratic term by $CM_2\Lambda^{-2}$, since $\sum_aq_a=1$ and the kernel has that second moment. Thus comparison through $q$ gives the required difference at most $C\delta(M_2+V_2)$. Evenness alone would not justify the reverse step.

To round, expand $g(s,\theta,a)=\sum_{k\in\Z^p}g_k(s,a)e^{2\pi ik\cdot\theta}$. The supremum and the variation in $s$ of $g_k$ are at most $C_m|k|^{-m}(M_m+V_m)$ for $k\ne0$. Apply Lemma~\ref{fewrounding} to the real and imaginary parts of $e^{2\pi ik\cdot\theta_i}$ with $|k|\le N^{\eps/p}$, of which there are $O(N^\eps)$. Summation by parts in time bounds the rounding error of these modes by $CN^{\eps-1}(M_m+V_m)$. For $m$ large in terms of $\eps$ and $p$ the other modes contribute $O(N^{-1}M_m)$. Forcing the last letter costs $O(N^{-1}M_0)$. Thus \eqref{prefixsmooth} holds with $\Delta=CN^\eps\delta$, and Lemma~\ref{transfer} gives $\Gamma_N(\cF_D)\le CN^{2\eps-2/(2+\tau')}$. Let $\eps\downarrow0$ and $\tau'\downarrow\tau(\alpha)$.

\subsection{One irrational frequency}
We prove the lower bounds for $\gamma_D$ in (c) and the order $1/N$. Let $q_0=1\le q_1<q_2<\cdots$ be the denominators of the convergents of $\alpha$. Recall $1/(2q_{l+1})\le\|q_l\alpha\|_\T\le1/q_{l+1}$ and $q_{l+2}\ge2q_l$.

\begin{lemma}\label{cfsums}
Let $q_l\ge2$ and $X\ge1$. Then
\begin{align*}
 \sum_{\substack{q_l\le k<q_{l+1}\\q_l\nmid k}}
 \frac1{k^2\|k\alpha\|_\T}
 &\le C\Bigl(\frac{\log 2q_l}{q_l}+\frac{\log2q_{l+1}}{q_{l+1}}\Bigr),\\
 \sum_{\substack{q_l\le k<q_{l+1}\\q_l\nmid k,\ k\le X}}
 \frac1{k\|k\alpha\|_\T}&\le C\log^2(2X).
\end{align*}
For $k=bq_l\le q_{l+1}$ one has $\|k\alpha\|_\T\ge b/(2q_{l+1})$. The constant $C$ is absolute.
\end{lemma}
\begin{proof}
The last statement follows from $b\|q_l\alpha\|_\T\le1/q_l\le1/2$. Write $\alpha=p_l/q_l+e$ and suppose $e>0$; the other case is symmetric. Then $q_le=\|q_l\alpha\|_\T$ and $0<ke<1/q_l$ in the given range. If $q_l\nmid k$, then $k\alpha\equiv i/q_l+ke$ modulo one with $i\equiv kp_l$, $1\le i\le q_l-1$, and the $i$ are distinct for the different $k$ in each block $bq_l<k<(b+1)q_l$. For $i\le q_l-2$ the distance to the integers is at least $\min\{i,q_l-1-i\}/q_l$, so these $k$ contribute at most $Cq_l\log2q_l$ to $\sum1/\|k\alpha\|_\T$ in each block. For $i=q_l-1$ the distance is $1/q_l-ke$, which is at least $1/(2q_l)$ if $k\le q_{l+1}/2$. In the remaining case use $q_{l+1}p_l\equiv-1$ modulo $q_l$, so $k=q_{l+1}-b'q_l$ with $b'\ge1$, and the distance is at least $b'q_le\ge b'/(2q_{l+1})$. Multiply by $k^{-2}$ or $k^{-1}$ and sum over $b$ and $b'$. In the second sum the last case occurs only if $q_{l+1}\le2X$.
\end{proof}

\paragraph{Fractional words by duality.}
Let $\mathcal U$ be a convex set of uniformly bounded functions $G(s,\theta,a)$ and put $\widehat G=\max_aG(\cdot,\cdot,a)$. For a word $x$ of length $n>N$ the minimax theorem \cite{sion}, applied to the compact convex set of fractional letters on the $N$-grid, gives fractional letters $p_{i,a}$ with
\begin{multline}\label{dual}
 \sup_{G\in\mathcal U}\Bigl[\int G\,\dd\nu_x-\frac1N\sum_{i,a}p_{i,a}G\bigl(\tfrac iN,(i-N)\alpha,a\bigr)\Bigr]\\
 \le\sup_{G\in\mathcal U}\Bigl[\int\widehat G\,\dd b_n-\int\widehat G\,\dd b_N\Bigr].
\end{multline}
Indeed for a fixed $G$ the best fractional letters choose a maximizing letter at each site. Suppose that every $G(s,\cdot,a)$ has $C^2$ norm at most one. Then $f=\widehat G(s,\cdot)$ is a maximum of smooth functions with second derivatives bounded below by $-C$. So $f''+C$ is a nonnegative measure on the circle of total mass $C$. Hence the Fourier coefficients satisfy
\begin{equation}\label{kink}
 |f_k|\le Ck^{-2},\qquad k\ne0 .
\end{equation}

\paragraph{Depth one.}
Take for $\mathcal U$ the functions independent of $s$ with $\|G\|_{C^4}\le1$. Since $|\frac1{n'}\sum_{j<n'}e^{-2\pi ijk\alpha}|\le\min\{1,1/(2n'\|k\alpha\|_\T)\}$, \eqref{kink} bounds the right side of \eqref{dual} by
\[
 C\sigma_N,\qquad \sigma_N=\sum_{k\ge1}\frac1{k^2}\min\Bigl\{1,\frac1{N\|k\alpha\|_\T}\Bigr\}.
\]
Apply the second part of Lemma~\ref{fewrounding} to $1,\cos2\pi\theta_i,\sin2\pi\theta_i,\cos4\pi\theta_i,\ldots$. First round any finite initial list, then take a subsequence of these rounded words that is constant; there are only finitely many words of length $N$. This gives one word satisfying all the frequency bounds. The coefficients of $G$ are $O(k^{-4})$ and the error of the functions of frequency $k$ is $O(1+k)$, so rounding costs $O(1/N)$. So does forcing the last letter. The attention numerators and denominators of a one-block decoder, divided by the length, are integrals of functions in a fixed multiple of $\mathcal U$, up to the start term $O(1/N)$. Therefore $\Gamma_N(\cF_1)\le C(\sigma_N+1/N)$.

The $k$ below the first $q_l\ge2$ contribute $O(1/N)$ to $\sigma_N$. By Lemma~\ref{cfsums} the non-multiples in the other blocks contribute $O(1/N)$ in total, and
\begin{equation}\label{sigmabound}
 \sigma_N\le\frac CN+C\sum_{l:\,q_l\ge2}\frac1{q_l^2}\min\Bigl\{1,\frac{q_{l+1}}N\Bigr\}.
\end{equation}
For $\mu'>\mu$ we have $q_{l+1}\le Cq_l^{\mu'-1}$. If $\mu<3$, take $\mu'<3$; the sum is at most $CN^{-1}\sum_lq_l^{\mu'-3}\le C/N$. With the lower bound in Theorem~\ref{fixed} this proves $\Gamma_N(\cF_1)\asymp1/N$. If $\mu\ge3$, split at $q_l=N^{1/(\mu'-1)}$. Both parts are dominated by geometric sums and are $O(N^{-2/(\mu'-1)})$. Hence $\gamma_1\ge\min\{1,2/(\mu-1)\}$.

\paragraph{Larger depth.}
Fix a large $m$. Let $\mathcal U$ consist of the functions $G(s,\theta,a)$ that are constant in $s$ on each open interval between consecutive multiples of $1/N$, with arbitrary values at these multiples, and satisfy $\sup_s\|G(s)\|_{C^m}+V\le1$, where $V$ is the total variation in $s$ in the $C^m$ norm. This set is convex. Write $f_s=\widehat G(s,\cdot)$ and $f_{s,k}$ for its Fourier coefficients.

We claim that the variation of $s\mapsto f_{s,k}$ is at most $C_mN^{1/m}/|k|$ for $k\ne0$. Consider one jump, of size $\zeta\le1$, from $f=\max_aG_a$ to $\tilde f=\max_a\widetilde G_a$. At almost every $\theta$ either the same letter attains both maxima, and $|f'-\tilde f'|\le\zeta$, or letters $a\ne b$ attain them, and then $|G_a-G_b|\le2\zeta$ and $|f'-\tilde f'|\le|G_a'-G_b'|+\zeta$. For $\phi=G_a-G_b$ we have
\[
 \int_\T|\phi'|\,\ind_{|\phi|\le2\zeta}\,\dd\theta\le C_m\zeta^{1-1/m}.
\]
To see this, divide $\T$ into $O(\zeta^{-1/m})$ intervals of length at most $\zeta^{1/m}$ and replace $\phi$ on each by its Taylor polynomial of degree less than $m$. The error is $O(\zeta)$ for $\phi$ and also for the integral of $|\phi'|$ over the interval. The polynomial has at most $m$ monotone pieces, and each contributes $O(\zeta)$. So the coefficient jumps by at most $\frac1{2\pi|k|}\int|f'-\tilde f'|\le C_m\zeta^{1-1/m}/|k|$. There are $O(N)$ jumps with sizes of total at most one, and H\"older's inequality proves the claim.

With \eqref{kink} and summation by parts, the contribution of $k\ne0$ to $\int\widehat G\,\dd b_{n'}$ for $n'\in\{n,N\}$ is at most
\[
 C\min\Bigl\{\frac1{k^2},\frac{N^{1/m}}{|k|N\|k\alpha\|_\T}\Bigr\}.
\]
The contributions of $k=0$ for $n$ and $N$ differ by $O(1/N)$, since $f_{s,0}$ has bounded variation. Sum over $k$ with Lemma~\ref{cfsums}, using $k^{-2}$ for $|k|>N$. The right side of \eqref{dual} is at most
\[
 CN^{1/m}\Bigl(\frac{\log^3(2N)}N+\sum_{l:\,q_l\ge2}\min\Bigl\{\frac1{q_l^2},\frac{q_{l+1}}{q_lN}\Bigr\}\Bigr)\le CN^{2/m-2/\mu'}
\]
for each fixed $\mu'>\mu$, by splitting at $q_l=N^{1/\mu'}$. Round the fractional letters by the first part of Lemma~\ref{fewrounding}, exactly as in the proof of (a), with $\eps=2/m$ and $m$ large. If $t$ is not a multiple of $1/N$, replace it by $\lfloor Nt\rfloor/N$ at cost $O(M_0(g)/N)$. The functions $g\ind_{(0,t]}$ in Lemma~\ref{transfer} are then multiples of members of $\mathcal U$, so \eqref{prefixsmooth} holds with $\Delta=CN^{C/m-2/\mu'}$. Letting $m\to\infty$ and $\mu'\downarrow\mu$ in Lemma~\ref{transfer} gives $\gamma_D\ge2/\mu$. If $\mu=2$ this is one, and $\gamma_D\le1$ always by Theorem~\ref{fixed}.

The two exponents reflect two resonance times. A kink at a fixed phase is resolved once the slow drift of the orbit has passed a full cell of length $1/q_l$, at $N\approx q_{l+1}$. A kink that moves with $s$ can follow the drift up to $N\approx q_lq_{l+1}$. We do not know whether decoders of depth two realize the second effect, that is, whether $\gamma_D=2/\mu$ for $D\ge2$.

\subsection{Upper estimates for the exponent}\label{upperexponentproof}
We prove (b), which also completes (c), because $(1+5)/3=2$. Let $J$ be as in (b), $\nu=|J|$, and suppose $\tau(\alpha_J)<\infty$. The orbit of $\alpha_J$ is equidistributed in $\T^J$. Fix $\Gamma_N(\cF_D)=O(N^{-s})$ with $0<s<1$. We show
\begin{equation}\label{diophantine}
 \|k\cdot\alpha_J\|_\T\ge c|k|^{-(\nu+5)/(3s)}\qquad(0\ne k\in\Z^J),
\end{equation}
so that $\tau(\alpha_J)\le(\nu+5)/(3s)$. With $|J|=r$ and $\tau(\alpha_J)=\tau(\alpha)$ this gives the first claim.

\paragraph{The decoders.}
For $a\in[-1,1]^J$, $\omega\in\T^J$ and $|y|\le\nu+1$ put
\[
 \varphi(\theta)=\sum_{j\in J}a_j\sin2\pi\theta_j,\quad
 I=\int_{\T^J}e^\varphi,\quad
 F=\frac1I(e^\varphi-e^y)_+,\quad
 Z=\int_{\T^J}F .
\]
Embed two letters $A,B$ and the start as $e_1+e_2$, $e_1-e_2$ and $e_1+e_4$, and further letters as $B$. These have equal norms, so linear maps can extract from the normalized embeddings a constant and the indicators of $A$ and of the start. Use one active block with two active heads and no feed-forward update. In the first head every token, including the start, has a key such that its logit at terminal-relative phase $\theta$ is $\varphi(\theta-\omega)$, and the value is the indicator of $A$. The second head has zero queries and keys, and its value is $e^y/I$ for $A$, a constant $\kappa>0$ for the start and zero otherwise. Write $c_1>0$ times the difference of the two outputs into the third coordinate and read out with $e_1+e_3$. For a word of length $n$ let $A$ also denote the set of $0\le j<n$ such that the letter at position $n-j$ is $A$. The third coordinate is
\[
 z=c_1\left(\frac{\sum_{j\in A}e^{\varphi(-j\alpha-\omega)}}{\sum_{j=0}^ne^{\varphi(-j\alpha-\omega)}}-\frac{|A|e^y/I+\kappa}{n+1}\right).
\]
Fix $c_1$ so small that $|z|\le1/4$. The output is $H(z)=(1+z)(2/w+\eta+z^2/w)^{-1/2}$. It is positive and $H'$ is bounded below there, as in Section~\ref{obstructionproof}. The caps are uniform in $a,\omega,y$. By equidistribution long words approach $z=c_1Z$. Comparing with the zero decoder, we obtain a constant $C$ such that with $\eps_N=C\Gamma_N(\cF_D)$ the following holds. For all parameters $a,\omega,y$ some word of length $n\le N$ satisfies
\begin{equation}\label{shortgood}
 z\ge c_1(Z-\eps_N).
\end{equation}

\paragraph{Concatenation of short words.}
Let $T=\sup|\sum_{j=0}^n(e^{\varphi(-j\alpha-\omega)}-I)|$ over $n,a,\omega$. The Fourier coefficients of $e^\varphi$ decay faster than exponentially, uniformly in $a$, and $\tau(\alpha_J)<\infty$. Hence $T\le\sup_a\sum_{k\ne0}|(e^\varphi)_k|/(2\|k\cdot\alpha_J\|_\T)<\infty$. Choose $\kappa\ge T/I$ for all $a$. Multiply \eqref{shortgood} by $(n+1)/c_1$. Replacing the first denominator by $(n+1)I$ costs at most $T/I$, since the first quotient is at most one. Therefore
\[
 \sum_{j=0}^nF(-j\alpha-\omega)\ge\sum_{j\in A}\frac{e^{\varphi(-j\alpha-\omega)}-e^y}I\ge(Z-\eps_N)(n+1)+\kappa-\frac TI\ge(Z-\eps_N)(n+1).
\]
Define $S_L(\omega)=\sum_{j<L}(F(-j\alpha-\omega)-Z)$ and $A_N=\sup\max_{l\le N}(-S_l(\omega))$, where the supremum is over all parameters. We have shown that every starting point $\omega$ has a block of some length $L\le N+1$ with $S_L(\omega)\ge-\eps_NL$. The point $\omega+L\alpha$ is again an admissible parameter. Concatenate such blocks until at most $N$ terms remain. This gives
\[
 A_{N'}\le\eps_NN'+A_N\qquad(N'\ge N).
\]
Taking $N'=2N$ and summing over dyadic $N$ yields $A_L\le CL^{1-s}$ for all $L\ge1$, since $s<1$.

On the other hand $-S_L$ has mean zero in $\omega$, and for $k\ne0$ its Fourier coefficient of frequency $\pm k$ has modulus $|F_k||\sum_{j<L}e^{2\pi ijk\cdot\alpha}|$. Testing against the density $1+\cos(2\pi k\cdot\omega+\beta)$ with a suitable $\beta$ shows $A_L\ge\frac2\pi|F_k|L$ whenever $L\|k\cdot\alpha\|_\T\le1/2$. Choose $L=\lfloor1/(2\|k\cdot\alpha\|_\T)\rfloor$. Then
\begin{equation}\label{coefficientbound}
 \sup_{a,y}|F_k|\le C\|k\cdot\alpha\|_\T^{\,s}.
\end{equation}

\paragraph{Slowly decaying coefficients.}
It remains to show $\sup_{a,y}|F_k|\ge c|k|^{-(\nu+5)/3}$. Put $\Lambda=|k|\ge1$ and $a=k/\Lambda$. Let $\rho_k$ be the complex measure on $[-\nu,\nu]$ given by $\int\psi\,\dd\rho_k=\int_{\T^J}\psi(\varphi(\theta))e^{-2\pi ik\cdot\theta}\dd\theta$. The integral representation of Bessel functions gives
\begin{equation}\label{bessel}
 \int e^{i\xi u}\rho_k(\dd u)=\prod_{j\in J}J_{k_j}(a_j\xi).
\end{equation}
Here $J_n$ is the Bessel function. If $|\xi-\Lambda|\le\Lambda^{1/3}/2$, then $a_j\xi=k_jx$ with $|x-1|\le\Lambda^{-2/3}/2\le|k_j|^{-2/3}/2$ for $k_j\ne0$. In this transition range $J_n(nx)\ge c\,n^{-1/3}$ for all $n\ge1$: for large $n$ this follows from the uniform Airy asymptotics \cite[10.20.4]{dlmf}, and for the remaining $n$ from the positivity of $J_n$ on $(0,n+n^{1/3}/2]$ and compactness. Also $J_{-n}(-nx)=J_n(nx)$ and $J_0(0)=1$. Hence \eqref{bessel} is at least $c\Lambda^{-\nu/3}$ in this range.

Let $\varpi\ge0$ be a smooth probability density supported in $[-1/2,1/2]$, $\chi_0(v)=\int\varpi(\zeta)e^{i\zeta v}\dd\zeta$, and
\[
 \chi(u)=\chi_0(\Lambda^{1/3}u)\,e^{i\Lambda u}\chi_1(u),
\]
where $\chi_1$ is a smooth cutoff equal to one on $[-\nu,\nu]$ and supported in $[-\nu-1,\nu+1]$. Averaging \eqref{bessel} over $\xi=\Lambda+\zeta\Lambda^{1/3}$ gives $|\int\chi\,\dd\rho_k|\ge c\Lambda^{-\nu/3}$. Two integrations by parts show
\[
 \chi(u)=\int_{-\infty}^u(e^u-e^y)e^{-y}\bigl(\chi''(y)-\chi'(y)\bigr)\dd y .
\]
Since $IF_k=\int(e^u-e^y)_+\rho_k(\dd u)$, integration against $\rho_k$ yields
\[
 c\Lambda^{-\nu/3}\le\int\bigl|I F_k(y)\bigr|\,e^{-y}|\chi''-\chi'|\,\dd y
 \le C\Lambda^2\Lambda^{-1/3}\sup_{|y|\le\nu+1}|F_k(y)|,
\]
because $\chi_0$ is a Schwartz function. This proves the claim. With \eqref{coefficientbound} it proves \eqref{diophantine}. The exponent $\gamma_D$ is at most one by Theorem~\ref{fixed}.

\paragraph{Frequencies with $\tau(\alpha)=\infty$.}
We extend the construction of Section~\ref{obstructionproof}. Let $\theta_0\in G$ attain
\[
 \varrho_N=\max_{\theta\in G}\min_{0\le j\le N}\mathrm{dist}(\theta,-j\alpha)
\]
and put $h^2=\min\{8\varrho_N^2/p,1/100\}$. Use the two heads of that section, with $w$ in place of the width eight, and the $A$ logit
\[
 h^2-\sum_{j=1}^p\bigl(1-\cos2\pi(\theta_j-\theta_{0j})\bigr),
\]
whose constant part comes from the plane of zero frequency. Since $1-\cos2\pi u\ge8u^2$ for $|u|\le1/2$, it is nonpositive at every phase $-j\alpha$, $0\le j\le N$. Hence short words again give outputs at most $H(0)$. In long words place $A$ exactly where the phase lies within $h/(2\pi)$ of $\theta_0$. There the logit is at least $h^2/2$. This set has Haar measure at least $ch^r$. Its measure is at most $1/2$, because some coordinate projection of $G$ contains a point at distance at least $1/3$ from zero and so $G$ contains two disjoint translates of the set. As before $\Gamma_N(\cF_D)\ge c\varrho_N^{r+2}$.

Suppose $\Gamma_N(\cF_D)=O(N^{-s})$ with $s>0$, so $\varrho_N\le CN^{-s/(r+2)}$. Let $k\cdot\alpha\notin\Z$, $\|k\cdot\alpha\|_\T\le1/4$ and $N=\lfloor1/(4\|k\cdot\alpha\|_\T)\rfloor$. Then $\|k\cdot j\alpha\|_\T\le1/4$ for $j\le N$. The nontrivial closed subgroup $\{k\cdot\theta:\theta\in G\}$ of $\T$ contains a point at distance at least $1/3$ from zero. So $\varrho_N\ge1/(12|k|)$ and $\|k\cdot\alpha\|_\T\ge c|k|^{-(r+2)/s}$. This contradicts $\tau(\alpha)=\infty$ and completes parts (b) and (c) of Theorem~\ref{exponent}.

\subsection{Standard frequencies}
We prove Corollary~\ref{standard}. Let $\beta=b^{-1/M}$, so $k\cdot\alpha=P(\beta)/(2\pi)$ with $P(x)=\sum_jk_jx^j$. If this is an integer $l$, then $P(\beta)=2\pi l$. Since $\pi$ is transcendental, $l=0$ and $P(\beta)=0$. Therefore the rational span of $1$ and the $\alpha_j$ has dimension $1+g$, where $g=[\mathbb Q(\beta):\mathbb Q]\le M$, and $\dim G=g$. If $k\cdot\alpha\notin\Z$ and $l$ is a nearest integer, then
\[
 0\ne2\pi\|k\cdot\alpha\|_\T=\bigl|P(\beta)+2il\log(-1)\bigr|,\qquad \log(-1)=i\pi .
\]
We use the form of Baker's theorem that includes an algebraic constant term: for fixed logarithms of algebraic numbers, a nonzero form $\beta_0+\sum_j\beta_j\log\zeta_j$, whose coefficients have bounded degree and naive height at most $H\ge2$, is bounded below by $H^{-C}$, with $C$ independent of the coefficients \cite[Theorem~3.1]{baker}. Here the logarithm is fixed, the coefficient degrees are bounded in terms of $b,M$, and their heights are at most a fixed power of $2|k|$, since $|l|\le C|k|$. Thus the displayed form is at least $c|k|^{-C'}$. It follows that $\tau(\alpha)<\infty$, and Theorem~\ref{exponent} applies.

For $M=64$ and $b=10^4$ we have $\beta=10^{-1/16}$, of degree $16$. For $b=5\cdot10^5=2^5\cdot5^6$ the polynomial $x^{64}-b$ is irreducible, because $b$ is positive and not a square. So $g=64$. This proves the corollary.

\section{Optimal recovery and exact-label lower bounds}\label{recoveryproof}
We prove Theorem~\ref{rate}, using the covering-radius estimate \eqref{radius}.
Uniform boundedness and $\Gamma_N\to0$ imply total boundedness by taking finite nets of restrictions in the finite cube of short outputs, with centers selected from the family. Conversely a finite uniform net of functions permits choosing one finite near-maximizing word for each pair of centers. The triangle inequality gives $\Gamma_N\to0$. Relative compactness is equivalent to equicontinuity on $K$ by Arzel\`a--Ascoli. For $\cF_\Omega$, nearest-word prediction costs at most $\Omega(\rho_N)$ and $\Gamma_N\le 2\Omega(\rho_N)$. Also the zero predictor costs at most one. Concavity gives $\Omega(Ct)\le\max(1,C)\Omega(t)$.

A density theorem alone does not ensure either exact agreement on a prescribed finite set or preservation of a modulus. We next handle both constraints.

\paragraph{Small-scale encoding.}
A register vector $z$ is stored in the residual stream as $\sigma z$. The decoded normalized vector
\[
 \frac{\sqrt\eta}{\sigma} R(\sigma z)=
 z(1+\sigma^2\|z\|^2/(w\eta))^{-1/2}
\]
tends to $z$ as $\sigma\downarrow0$, together with its derivatives in $z$, uniformly on bounded sets. A single gated unit adds the product of two linear forms $a,b$ in the limit by writing $\sigma(2/\gamma)\silu(\gamma a)b$ as $\gamma\downarrow0$. With a constant register this gives copies, additions and products. Finitely many blocks without attention therefore approximate any polynomial of the registers.

\begin{lemma}[Length-only interpolation]\label{interp}
Let $p_n=1/(n+1)$. Given a $C^1$ function $F$ on $[0,1/2]$, a finite set $E$ of distinct $p_n$ and any $\xi>0$, there is an actual decoder whose outputs are $H(p_n)$, with $\|H-F\|_{C^1}<\xi$ and $H=F$ on $E$.
\end{lemma}
\begin{proof}
Use one uniform attention step reading a start indicator, ignoring the identities of ordinary letters. Arrange the post-attention vector at every ordinary position as $(1,0,p_i,0,\ldots)$ with $p_i=1/(i+1)$, using a separate start embedding and scaling the value. All subsequent layers are pointwise. Denote $t=p_i$. Using the small-scale encoding (scale this post-attention vector by $\sigma$), a pointwise computation can approximate any polynomial in $t$ in $C^1$ since all the elementary small-scale approximations converge together with their first derivatives on bounded sets. Store any finite list of such polynomials in separate coordinates and use scaled final normalized coordinates as features. The width can grow here. The initial value scaling can be set exactly for the chosen start embedding. The final common normalization still converges in $C^1$ to the identity in decoded units.

Approximate $F$ in $C^1$ by a polynomial (approximate its derivative uniformly and integrate). Store it and all Lagrange basis polynomials on $E$ in the same computation. The latter feature evaluation matrix tends to the identity. Adjust the linear readout by the inverse of this matrix applied to the interpolation residual. For fixed $E$ the basis norms are finite and the inverse stays bounded. Taking the initial errors arbitrarily small proves the assertion.
\end{proof}

\paragraph{A pair of indistinguishable teachers.}
Let $d_n^*=W_1(b_n,b)$, $s=\min_{m\le N}d_m^*$ and $a=\min\{1,\Omega(s)\}$. On lengths including infinity ($d_\infty^*=0$) set
\[
 q_n=\tfrac14\max\{0,a-\Omega(d_n^*)\}.
\]
This vanishes for $n\le N$, tends to $a/4$, and has modulus $\Omega/4$ in $d$ by projection, the reverse triangle inequality and subadditivity of a concave modulus. Replace it by $\tilde q_n=\min(q_n,a/8)$. This preserves the modulus and makes the tail exactly constant. Hence $\tilde q_n=F(p_n)$ for some $C^1$ function constant near zero (interpolate the finite remainder with flat endpoint derivatives). Apply Lemma~\ref{interp} with $E=\{p_1,\ldots,p_N\}$. The perturbation between lengths $n,m$ varies by at most
\[
 \xi |p_n-p_m|\le \xi|1/n-1/m|\le 2\xi\,d(x,y)
\]
by the mean time test. Choose $\xi<a/32$ and $2\xi\,\diam K\le\Omega(\diam K)/2$. By concavity the perturbation uses at most half the modulus. The resulting $f$ and $-f$ are in $\cF_\Omega$, are exactly zero through length $N$, and have opposite limiting values of magnitude at least $3a/32$. This proves the lower bounds of Theorem~\ref{rate}, by the triangle inequality for any recovery rule. The construction uses the start token, with weights and depth allowed to depend on $N$.

\paragraph{Examples of rates.}
For one irrational frequency with $\|k\alpha\|_{\T}\ge c/|k|$ for all nonzero integers, \eqref{frequency} gives $L_N\gtrsim\sqrt N$, and partitioning the circle into $\lfloor\sqrt N\rfloor$ arcs and comparing multiples gives $L_N\lesssim\sqrt N$. The golden ratio is an example by its quadratic equation and the integer norm of $k\alpha-j$. In contrast for $\alpha=\sum_{j\ge1}10^{-j!}$ and $q=10^{j!}$ one has $0<\|q\alpha\|_\T\le 2q^{-j}$ for large $j$. At $N=q^j$, $L_N\le q+2$. Thus no positive power of $N^{-1}$ bounds $\Gamma_N$ for the Lipschitz ball with this second frequency.

\appendix
\numberwithin{equation}{section}
\section{Multihead refinement of the testing exponent}\label{moreheadsproof}
We prove Theorem~\ref{exponent}(d), building on Section~\ref{upperexponentproof}. The additional heads implement a profile whose cubic term vanishes. Put
\[
 \psi(t)=\sinh(\sin t)=t-\frac{t^5}{15}+O(t^7),\qquad
 \Phi_a(\theta)=\sum_{j\in J}a_j\psi(2\pi\theta_j),\qquad |a_j|\le1,
\]
and set $F_y=(\Phi_a-y)_+$ for $|y|\le S_\nu+1$, where $S_\nu=\nu\sinh1$.

\paragraph{Implementation and concatenation.}
Use the equal-norm embeddings and final readout of part (b). For each $j\in J$, two heads have logits $\sin2\pi(\theta_j-\omega_j)$ and $-\sin2\pi(\theta_j-\omega_j)$, independent of the token, and values equal to the indicator of $A$. Their partition functions have the same Haar mean
\[
 I_0=\int_\T e^{\sin2\pi\theta}\dd\theta
     =\int_\T e^{-\sin2\pi\theta}\dd\theta .
\]
Weight their outputs by $I_0a_j/2$ and $-I_0a_j/2$, respectively. One further uniform head has value $y$ on $A$, $\kappa$ on the start, and zero on the other letters, and its output is subtracted. Write a fixed sufficiently small multiple $c_1$ of this total into the third coordinate. No zero-frequency plane is required: the last head uses zero queries and keys.

Since $\tau(\alpha_J)<\infty$, the partial sums of $e^{\pm\sin2\pi(\theta_j-\omega_j)}-I_0$ are uniformly bounded in their length and in $\omega_j$, by the same Fourier argument as in (b). Replacing each head denominator by $(n+1)I_0$ therefore costs at most $C/(n+1)$, uniformly in $a,\omega,y$. Choose the fixed $\kappa$ larger than the sum of these error constants. Long words selected by $\Phi_a(-j\alpha-\omega)>y$ approach $z=c_1\int F_y$. The short-word comparison and concatenation argument from (b) now apply with $F_y$ in place of $F$. Hence, if $\Gamma_N=O(N^{-s})$ for $0<s<1$, then
\begin{equation}\label{flatcoefficientupper}
 \sup_{a,y}|(F_y)_k|\le C\|k\cdot\alpha_J\|_\T^s\qquad(0\ne k\in\Z^J).
\end{equation}
All weights, including $\kappa$ and $c_1$, are bounded independently of $k$ and $N$.

\paragraph{A fifth-order stationary point.}
For an integer $n\ge1$ write
\[
 B_n(v)=\frac1{2\pi}\int_{-\pi}^{\pi}e^{i(v\psi(t)-nt)}\dd t .
\]
This is real by oddness of $\psi$. There are constants $c_0,c_2>0$ and $n_0$ such that
\begin{equation}\label{fifthtransition}
 B_n(nx)\ge c_2n^{-1/5}
 \quad\text{if }n\ge n_0\text{ and }|x-1|\le c_0n^{-4/5}.
\end{equation}
Here is a direct justification. We have $\psi'(t)=\cos t\cosh(\sin t)<1$ except at $t=0$ modulo $2\pi$. Where $\cos t>0$, this follows from
$\sqrt{1-v^2}\cosh v<1$ for $0<|v|<1$: the logarithmic derivative for $v>0$ is $-v/(1-v^2)+\tanh v<0$. On setting $t=n^{-1/5}u$, the Taylor expansion of $\psi$ gives, uniformly for bounded $v$,
\[
 n^{1/5}B_n\bigl(n(1+vn^{-4/5})\bigr)
 \longrightarrow \mathcal A(v)
 =\frac1{2\pi}\int_\R e^{i(vu-u^5/15)}\dd u .
\]
The integrals on the right are oscillatory integrals. To justify uniform convergence, first restrict to $|u|\le R$. On the remaining small-$t$ region the phase derivative has size at least $cn t^4$ for sufficiently large $R$, and is monotone on each side of zero, so integration by parts bounds its contribution by $Cn^{-1/5}R^{-4}$. Away from zero the derivative is bounded away from zero before multiplication by $n$, giving $O(n^{-1})$. These bounds also show continuity of $\mathcal A$ near zero. Finally,
\[
 \mathcal A(0)=\frac{15^{1/5}}{5\pi}\,\Gamma(1/5)\cos(\pi/10)>0 .
\]
Taking $c_0$ sufficiently small proves \eqref{fifthtransition}.

\paragraph{Fourier coefficients of the positive part.}
Put $\Lambda=|k|$. For $|k_j|\ge n_0$ choose $a_j=k_j/\Lambda$, and put $a_j=0$ if $k_j=0$. For the finitely many remaining values $n=|k_j|$, choose a fixed $b_n\in(0,1)$ with $B_n(b_n)\ne0$, and set $a_j=\operatorname{sgn}(k_j)b_n/\Lambda$. Such $b_n$ exist: $B_n'(0)\ne0$ for odd $n$, whereas $B_n''(0)\ne0$ for positive even $n$. This follows by expanding $\psi=\sinh(\sin t)$ and $\psi^2=(\cosh(2\sin t)-1)/2$ in Fourier series; the indicated odd and even coefficients are nonzero.

Let $\rho_k$ be the pushforward under $\Phi_a$ of $e^{-2\pi ik\cdot\theta}\dd\theta$. Its Fourier transform factors as
\[
 \int e^{i\xi u}\rho_k(\dd u)=\prod_{j\in J}B_{k_j}(a_j\xi),
\]
with $B_{-n}(-v)=B_n(v)$ and $B_0(0)=1$. For $|\xi-\Lambda|\le c_0\Lambda^{1/5}$, \eqref{fifthtransition} bounds every large-mode factor below by $c|k_j|^{-1/5}$. The small-mode factors stay away from zero and keep a constant sign for all sufficiently large $\Lambda$. Thus the product has a constant sign and absolute value at least $c\Lambda^{-\nu/5}$ throughout this interval. Bounded $\Lambda$ is handled by the same nonvanishing argument, with finitely many choices absorbed into the constant.

Choose a nonnegative smooth probability density $\varpi$ supported in $[-c_0,c_0]$. Let $\chi_1$ be a smooth cutoff equal to one on $[-S_\nu,S_\nu]$ and supported in $[-S_\nu-1,S_\nu+1]$. Set
\begin{align*}
 \chi_0(v)&=\int\varpi(\zeta)e^{i\zeta v}\dd\zeta,\\
 \chi(u)&=e^{i\Lambda u}\chi_0(\Lambda^{1/5}u)\chi_1(u).
\end{align*}
Averaging the preceding product gives $|\int\chi\,\dd\rho_k|\ge c\Lambda^{-\nu/5}$. The Schwartz decay of $\chi_0$ gives $\|\chi''\|_{L^1}\le C\Lambda^{9/5}$. Since
\[
 \chi(u)=\int_\R(u-y)_+\chi''(y)\dd y,\qquad
 (F_y)_k=\int(u-y)_+\rho_k(\dd u),
\]
we obtain
\begin{equation}\label{flatcoefficientlower}
 \sup_{a,y}|(F_y)_k|\ge c|k|^{-(\nu+9)/5}.
\end{equation}
Combining \eqref{flatcoefficientupper} and \eqref{flatcoefficientlower} yields $\tau(\alpha_J)\le(\nu+9)/(5s)$, proving (d). The bound by one again follows from the fixed witness in Theorem~\ref{fixed}.

\section*{Funding}
This research did not receive any specific grant from funding agencies in the public, commercial, or not-for-profit sectors.

\section*{Declaration of competing interest}
The author declares that there are no known competing financial interests or personal relationships that could have appeared to influence the work reported in this paper.

\section*{Data availability}
No data was used for the research described in this article.

\section*{Declaration of generative AI and AI-assisted technologies in the manuscript preparation process}
The author used Claude (Anthropic) to carry out calculations for examples, further develop ideas, and help with writing. The author is fully responsible for the content of this paper.

\end{document}